\documentclass[10pt,twocolumn,letterpaper]{article}

\usepackage[pagenumbers]{cvpr} 

\definecolor{cvprblue}{rgb}{0.21,0.49,0.74}
\usepackage[pagebackref,breaklinks,colorlinks,allcolors=cvprblue]{hyperref}

\def\confName{CVPR}
\def\confYear{2027}

\usepackage[table]{xcolor}
\usepackage{xcolor,booktabs,multirow,colortbl,tabularx}  
\definecolor{oursrow}{HTML}{E4F0FA}
\newcommand{\arrup}{\textcolor[HTML]{2E9E4F}{$\uparrow$}}              
\newcommand{\arrdn}{\textcolor[HTML]{E03C31}{$\downarrow$}}            
\newcommand{\pz}{\phantom{0}}                                          
\newcolumntype{Z}{>{\centering\arraybackslash}X}                       
\newcolumntype{Q}{>{\columncolor{oursrow}\centering\arraybackslash}X} 
\newcolumntype{U}{>{\columncolor{oursrow}[\tabcolsep][0pt]\centering\arraybackslash}X} 
\providecommand{\tbd}[1]{\textcolor{red}{#1}}                          

\title{TrustIntervene: Certified Interventions via World Modeling for Real-Robot Agentic Reinforcement Learning}

\author{Zeyi Liu$^{1,2}$, Kexian Li$^{2}$, Yicong Ye$^{2}$, Yudong Lin$^{2}$, Haoyuan Deng$^{2}$, Hongye Cao$^{3,2}$ \\
Chunhua Yang$^{1}$, Weihua Gui$^{1}$, Keke Huang$^{1,\dagger}$, Ziwei Wang$^{2,\dagger}$ \\
$^{1}$ Central South University,
$^{2}$ Nanyang Technological University,
$^{3}$ Nanjing University \\
{\tt\small liuzeyi@csu.edu.cn, huangkeke@csu.edu.cn, ziwei.wang@ntu.edu.sg}
}

\begin{document}
\maketitle
\begingroup
\renewcommand{\thefootnote}{\fnsymbol{footnote}}
\footnotetext[2]{Corresponding authors.}
\endgroup
\begin{abstract}
Human-in-the-Loop reinforcement learning (HIL-RL) enables robots to learn precise manipulation in the real world, but its training relies on extensive interventions from human supervisors. Recent work introduces intervention agents that automate these interventions by replaying demonstrations or learning from human recovery experience. However, existing agents intervene open-loop, without anticipating the consequences of their corrections. Unverified corrections waste costly robot interaction and contaminate the replay buffer, trading sample efficiency for reduced human effort. We propose TrustIntervene, a closed-loop agentic intervention framework in which a hierarchical policy proposes corrections and a world model certifies them before execution. Specifically, we train RoleWorld, an action-conditioned world model that imagines the future as task-role masks with metric depth and estimates task progress. We then compose skills for stage recognition, progress recovery, and safe fallback into a training-free intervention hierarchy. Finally, the agent imagines each correction with RoleWorld and filters out those that would reduce progress and degrade task-role relations before execution. Experiments on six real-robot tasks show that TrustIntervene achieves the highest 93.8\% task success rate and reduces the human intervention rate by 9.0\%, substantially improving the training efficiency of real-world RL. \noindent\href{https://liuzeyi25.github.io/TrustIntervene-website/}{\textbf{Project page}}
\end{abstract}
    
\section{Introduction}
\label{sec:intro}


Real-world reinforcement learning (RL) enables robots to acquire complex, precise manipulation skills in physical environments through trial-and-error interaction~\cite{lei2025rl, luo2024serl, xu2026rl}. Different from large-scale RL in simulation, real-world RL is constrained by single-threaded training, costly physical interaction, and safety risks~\cite{deng2026e2hil}. Human-in-the-Loop RL (HIL-RL) substantially addresses these challenges by incorporating real-time operator intervention when the RL policy goes wrong~\cite{luo2025precise, rss2025_conrftareinforce}, substantially improving the sample efficiency of real-robot RL.

\begin{figure*}[t]\centering
    \includegraphics[width=15cm]{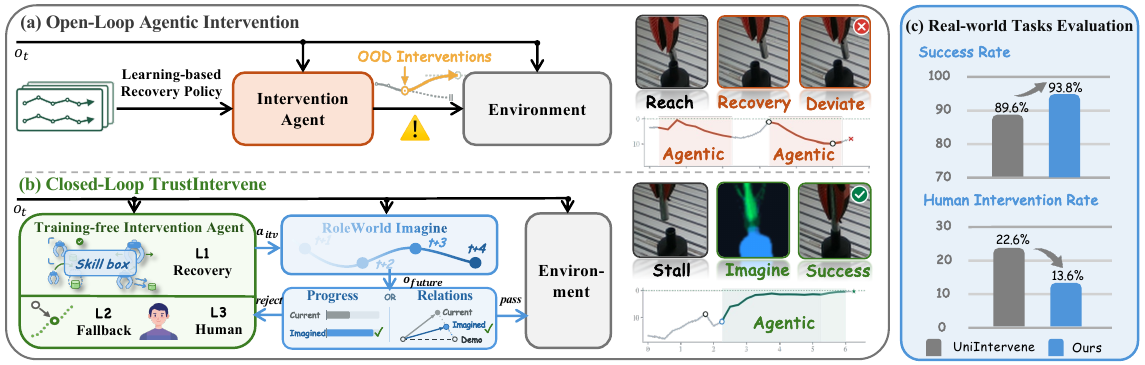}
    \caption{TrustIntervene closes the loop of agentic intervention by certifying the intervention through world-model imagination.}
    \label{teaser}
\end{figure*}

Despite these gains, HIL-RL relies on continuous human supervision, which is a major bottleneck for scaling real-world RL. To reduce this burden, recent work introduces intervention agents that replace the human operator in the training loop and autonomously decide when and how to intervene. Existing agents follow two paradigms, including demonstration-guided and learning-based. The former one relies on only a few demonstrations, they constrain exploration by the distance between the policy rollouts and the demonstration distribution~\cite{lin2026uniintervene++}, and return the robot to this distribution when exploration stalls~\cite{liu2026one}. The latter one triggers interventions according to predicted action values and executes interventions with a policy learned from recovery data~\cite{deng2026uniintervene}. Both paradigms enable effective real-robot agentic RL and reduce the human intervention rate. However, these agents operate open-loop, as shown in Fig.~\ref{teaser}, they decide when and how to intervene, but not whether a correction benefits the task.

We argue that human corrections are effective because operators reliably anticipate their consequences, whereas open-loop agents lack such foresight and thus incur a hidden cost of automated intervention. When a correction with an unforeseen consequence fails, it harms both execution and the actor process. On the execution side, it wastes costly robot interaction, and the episode still ends in a human takeover. On the learner side, its intervention data contaminate the replay buffer, reducing sample efficiency and inducing repeated interventions in similar situations. Consequently, unreliable intervention agents may not reduce the cost of supervision but merely transfer it from the operator to the robot and the training stage. This is particularly pronounced for learning-based agents, whose recovery policies are fitted to limited recovery data and become unreliable in failure states that the data do not cover.

To address these issues, we propose TrustIntervene, a closed-loop agentic intervention framework in which a training-free hierarchy proposes interventions and an action-conditioned world model certifies them before they execute. Specifically, we first train a world model named RoleWorld to imagine the outcome of an action as task-role masks with metric depth, from which it estimates task progress and measures the 3D relations among the gripper, object, and target. Then, we build a training-free intervention hierarchy that proposes stage-specific interventions to restore task-role relations and follows the nearest demonstration as a safety fallback. Finally, the agent screens each proposal with RoleWorld, rejects it only when both progress and relations regress, and falls back to demonstrated motion once the recovery action is rejected.
The compact mask–depth space allows RoleWorld to adapt to real-world task with few data, while the hierarchy intervenes with no recovery data needs and always retains a safe fallback. On six real-robot tasks, TrustIntervene reduces the human intervention rate by 9\% and increases the task success rate to 93.8\%.
Our main contributions are summarized as follows:
\begin{enumerate}
    \item We propose TrustIntervene, a closed-loop agentic intervention framework that certifies the intervention with a world model before execution, mitigating the hidden cost of open-loop intervention in real-world RL.

    \item We develop a world model in the joint space of mask and depth that predicts action outcomes and task progress, together with a training-free intervention hierarchy that escalates the intervention to progressively safer policies whenever an intervention fails certification.

    \item Experiments on six real-robot manipulation tasks show a higher success rate and a lower human intervention rate than existing methods, with fewer harmful interventions and human takeovers than the open-loop agent.
\end{enumerate}

\section{Related Work}
\label{sec:formatting}

\subsection{Human-in-the-Loop Reinforcement Learning}

Human guidance makes physical policy learning tractable when autonomous exploration becomes unsafe or unproductive. 
The idea descends from interactive imitation learning~\cite{kelly2019hg, ross2011reduction}, where an expert relabels or takes over rollouts directly.
HIL-SERL turned it into a complete recipe for real-robot RL, replaying corrections as demonstrations in RLPD~\cite{ball2023efficient, luo2025precise}, and reaches further dexterous and bimanual manipulation~\cite{liu2026hil, xiao2026rove}. 

Subsequent work aims to utilize human interaction data more efficiently and reduce human effort by following two paths. The first refines credit assignment for intervened transitions.
Rather than replaying every correction as an optimal demonstration, it weights each intervention by the operator trust, critic uncertainty, or action consistency~\cite{zhao2026bee, zhao2025real,liu2025robot}. RLIF treats the takeover itself as a negative reward, so the policy learns not to provoke it~\cite{luo2024rlif}. PACT and FlowPRO turn the human and policy actions at the takeover into a preference that calibrates the critic or the actor~\cite{liu2026preference, wu2026flowpro}, and E2HiL selects replay samples by their effect on policy entropy~\cite{deng2026e2hil}. The second refines the timing of takeover, letting a learned detector of irreversibility or failure, rather than the operator, decide when help is requested~\cite{xie2022ask,pmlr-v267-cai25e, pmlr-v164-hoque22a}. Both paths leave the human as the sole source of corrections, so human time still scales with the number of situations the policy cannot resolve. TrustIntervene leaves the learner untouched and acts on the other side of the loop: it supplies the corrections and admits them to the demonstration buffer only after certification.

\subsection{Automated Intervention and Recovery}
Replacing the operator requires the intervention agent to decide when to intervene and how to recover. Prior work accordingly divides into triggers and recoveries. Triggers began as safety critics that predict a violation~\cite{thananjeyan2021recovery, li2026failure} and now also read stalled progress~\cite{agia2024unpacking} or a world-model anomaly~\cite{liu2024multi} as the signal to step in. Recoveries come from a backward policy~\cite{eysenbach2018leave, sharma2022state}, from a policy trained on synthesized failures~\cite{dai2025racer}, from a VLM that diagnoses the failure and redirects the policy~\cite{zhao2026flare, zeng2026diagnose}, or from demonstrations and geometric constraints that need no failure at all~\cite{gao2025out, huang2024rekep}. Among the agents, AutoSERL guides exploration from a single demonstration~\cite{liu2026one}, UniIntervene++ learns when to enter and exit~\cite{lin2026uniintervene++}, UniIntervene triggers on value degradation and recovers with a policy fitted to past interventions~\cite{deng2026uniintervene}, and AGPS delegates the correction to a multimodal agent with semantic priors~\cite{chen2026accelerating}. None judges a correction before it runs, so its effect is known only afterward, and the recovery UniIntervene learns presupposes failure and intervention data that a new task lacks. TrustIntervene certifies interventions with a world model before execution and escalates to a safer policy or human takeover when certification fails. It needs only the demonstrations that RLPD already requires.

\section{Methods}
\label{sec:method}

\newcommand{\Lone}{\text{\texttt{L1}}}
\newcommand{\Ltwo}{\text{\texttt{L2}}}
\newcommand{\Lthree}{\text{\texttt{L3}}}

\begin{figure*}[t]\centering
    \includegraphics[width=15cm]{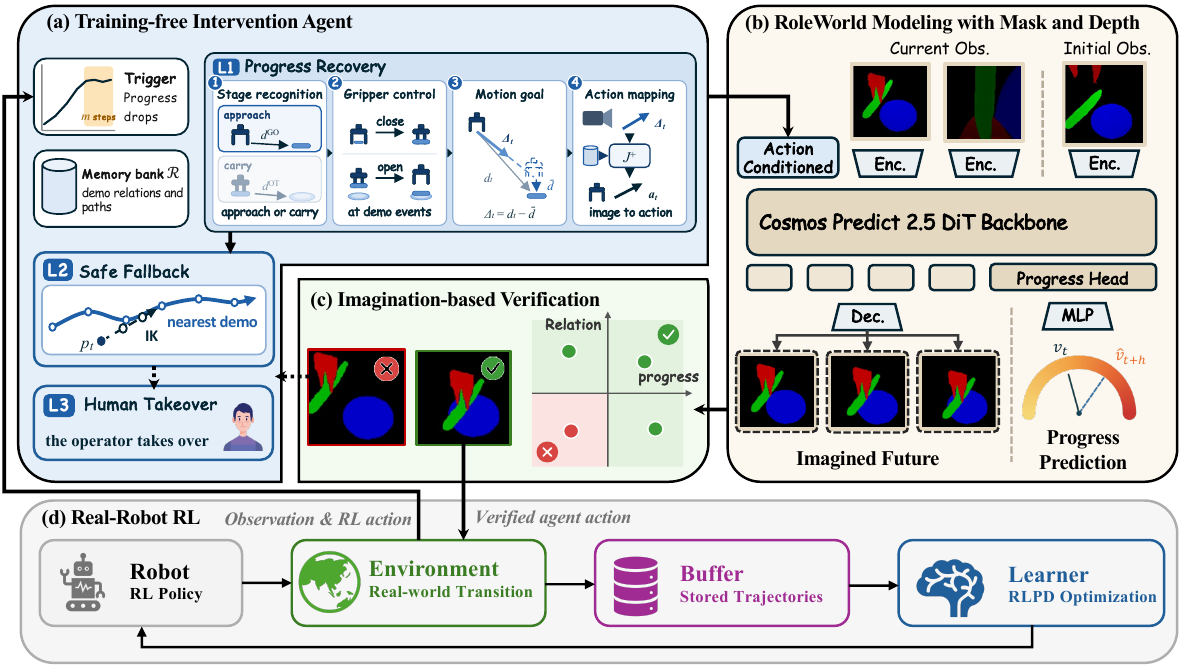}
    \caption{TrustIntervene uses one world model, RoleWorld, both to trigger a training-free agent when progress drops and to certify its interventions by imagining their outcomes.}
    \label{pipeline}
\end{figure*} 
In this section, we first formulate the agentic intervention problem in real-robot RL (\cref{sec:setup}) and then introduce RoleWorld, which imagines action outcomes and estimates task progress in a mask–depth space (\cref{sec:roleworld}). A training-free hierarchical intervention agent uses RoleWorld to decide when to intervene and to propose candidate interventions at increasingly safe levels (\cref{sec:hierarchy}). Finally, we integrate these components into a certified closed loop, in which RoleWorld verifies the candidate intervention before execution (\cref{sec:loop}). The overall pipeline is shown in Fig.~\ref{pipeline}.

\subsection{Problem Statement}
\label{sec:setup}
Real-robot manipulation can be formulated as a Markov decision process $\mathcal{M}=(\mathcal{S},\mathcal{A},\mathcal{P},r,\gamma)$, where $\mathcal{S}$ and $\mathcal{A}$ are the state and action spaces, $r$ is the reward, and $\gamma$ is the discount factor.  RL seeks a policy $\pi_\theta(a_t|o_t)$ that maximizes the expected return $\mathbb{E}_{\pi_\theta}\big[\sum_{t=0}^{T}\gamma^{t}r_t\big]$ under a sparse success reward $r_t\in\{0,1\}$ and horizon $T$.

HIL-SERL~\cite{luo2025precise} accelerates this learning with human interventions and optimizes $\pi_\theta$ with RLPD~\cite{ball2023efficient}. The critic $Q_\phi$ is regressed onto the Bellman target $y_t$, and the actor is updated by maximizing the value with entropy regularization:
\begin{equation}
\begin{aligned}
  \mathcal{L}_{\text{critic}}&=\mathbb{E}_{(o_t,a_t,r_t,o_{t+1})\sim\mathcal{B}}\big[(Q_\phi(o_t,a_t)-y_t)^{2}\big]\\
  \mathcal{L}_{\text{actor}}&=-\mathbb{E}_{o_t\sim\mathcal{B}}\big[Q_\phi(o_t,\pi_\theta(o_t))+\alpha\mathcal{H}(\pi_\theta(\cdot|o_t))\big]
\end{aligned}
  \label{eq:rlpd}
\end{equation}
where $\mathcal{B}$ is drawn equally from a demo buffer $\mathcal{D}_{\text{demo}}$ and a replay buffer $\mathcal{D}_{\text{replay}}$, $Q_{\bar\phi}\triangleq\min(Q_{\bar\phi_1},Q_{\bar\phi_2})$ is the clipped target Q-value, $\alpha$ is the temperature, and $\mathcal{H}$ is the entropy.

Human interventions make real-robot RL efficient, but the operator must supervise every episode to decide when and how to intervene. Agentic RL delegates these decisions to an intervention agent. However, existing methods ignore the outcome prediction that human operators naturally imagine before intervention. Formally, the agent decides whether to intervene at step $t$, $z_t\in\{0,1\}$, which intervention action to take, $a^{\mathrm{int}}_t\in\mathcal{A}$, and whether this action will help, $C_t(a^{\mathrm{int}}_t)\in\{0,1\}$. The robot executes:
\begin{equation}
  a_t=\begin{cases}
    \pi_\theta(o_t), & z_t=0\\
    a^{\mathrm{int}}_t, & z_t=1,\ C_t(a^{\mathrm{int}}_t)=1\\
    a^{\mathrm{H}}_t, & z_t=1,\ C_t(a^{\mathrm{int}}_t)=0
  \end{cases}
  \label{eq:agent}
\end{equation}
where $a^{\mathrm{H}}_t$ is the safe action from human or fallback. If agents execute every intervention they choose, i.e., $C_t\equiv1$, unreliable intervention actions make interaction unsafe and inject noise into learning, especially when a learned recovery policy encounters out-of-distribution failures. In this paper, we instead evaluate $C_t$ before execution by imagining the outcome of $a^{\mathrm{int}}_t$ to make a reliable decision.

\subsection{RoleWorld Modeling and Progress Prediction}
\label{sec:roleworld}

Imagining the outcome of an intervention action requires a model to predict its effect in physical environment. Building on mask-based world modeling~\cite{lou2026mask}, RoleWorld represents the gripper, object, and target in three channels. The representation $X_t$ has one channel per role: the element-wise product of the role mask and the depth map, so each channel holds the metric depth of the gripper, object, or target and is zero elsewhere, creating a simple 3D space. The sim2real bridge is built on consistent semantics, actions, and depth space, and the mechanism compresses the adaptation cost of RGB style and data distribution.

\paragraph{Action-Conditioned World Modeling.}
We pre-train RoleWorld on LIBERO~\cite{liu2023libero} and adapt it to the real robot with a few collected demonstrations. Visual foundation models are used to generate the role masks~\cite{cheng2024putting, ravi2025sam}. RoleWorld builds on Cosmos Predict 2.5~\cite{ali2025world} and encodes $X_t$ into a latent $e_t=E_\omega(X_t)$. Given an action chunk $a_{t:t+h-1}$, it predicts the next $h$ frames:
\begin{equation}
\begin{aligned}
  \hat e^{\mathrm{fut}}_t=F_\omega(e_t,a_{t:t+h-1}), \hat X_{t+1:t+h}=D_\omega(\hat e^{\mathrm{fut}}_t)
\end{aligned}
  \label{eq:wm}
\end{equation}
where $E_\omega$ and $D_\omega$ are the VAE encoder and decoder, $F_\omega$ denotes action-conditioned latent generation, and $\hat e^{\mathrm{fut}}_t$ is the future latent. We train the DiT with the rectified-flow velocity loss in the latent space. For world-model adaptation, we augment real-robot demonstrations with eligible time-reversed windows and their corresponding inverse actions. This augmentation exposes RoleWorld to retreating motion that successful demonstrations do not contain.

\paragraph{Progress Predictor.}
Each task has its own progress predictor $V_\psi$ trained on top of the frozen backbone to estimate the progress of the current frame. For each camera $c$, the VAE encodes the initial and the current frame into latents $e^{c}_0$ and $e^{c}_t$, from which the frozen DiT extracts token features $f^{c}_0$ and $f^{c}_t$ at its intermediate layers. Estimating current progress from these features requires neither an action input nor image decoding. Cross-attention lets the current tokens query the initial tokens, so that progress is measured against the initial configuration of the episode. The outputs of the two cameras are then concatenated and mapped by an MLP to a progress value in $[0,1]$:
\begin{equation}
V_\psi(e_0,e_t)=\sigma\big(\mathrm{MLP}\big[\textstyle\bigoplus_{c}\mathrm{CA}(f^{c}_t,f^{c}_0)\big]\big)
  \label{eq:head}
\end{equation}
where $\mathrm{CA}(f^{c}_t,f^{c}_0)$ denotes the cross-attention from the current to the initial tokens, $\bigoplus_c$ concatenates over the two cameras, and $\sigma$ is the sigmoid. We use demonstrations to get uniform time labels $\bar v^n_t=t/T_n$:
\begin{equation}
\mathcal{L}_{\text{prog}}=\mathbb{E}_{n,t}\big[(V_\psi(e^n_0,e^n_t)-\bar v^n_t)^2\big]
  \label{eq:prog}
\end{equation}
where $e^n_t$ is the latent of frame $t$ in trajectory $n$ and $\bar v^n_t$ is its label, $t/T_n$ for a demonstration of length $T_n$.

\paragraph{Imagined Outcome.}
RoleWorld describes the outcome of the action chunk $a_{t:t+h-1}$ by two quantities, the imagined progress $\hat v_{t+h}$ and the imagined 3D positions $\hat\mu^{k}_{t+h}$ of the three task roles $k\in\{\mathrm{grip},\mathrm{obj},\mathrm{tgt}\}$:
\begin{equation}
\begin{aligned}
  \hat v_{t+h}&=V_\psi\!\left(e_0,\;E_\omega(\hat X_{t+h})\right) \\
  \hat\mu^{k}_{t+h}&=\operatorname*{mean}_{u:\,\hat X^{k}_{t+h}(u)>0}\ \Pi^{-1}\big(u,\hat X^{k}_{t+h}(u)\big)
\end{aligned}
  \label{eq:imagine}
\end{equation}
where $\hat X_{t+h}$ is the last frame of the predicted chunk. Since the value $\hat X^{k}_{t+h}(u)$ at pixel $u$ is the depth of that role $k$ and zero elsewhere, the pinhole model with the camera intrinsics back-projects every nonzero pixel to a 3D point $\Pi^{-1}(u,\hat X^{k}_{t+h}(u))$ in the camera frame, and the centroid of these points locates the role. As the depth is metric, the positions are in meters. The same readout on the observed $X_t$ gives the current positions $\mu^{k}_t$.

\subsection{Training-Free Intervention Hierarchy}
\label{sec:hierarchy}
Our intervention agent is organized as a hierarchy of three levels with increasing safety. \Lone{} progress recovery repairs the task-role relations in place with a chain of skills, \Ltwo{} safe fallback continues the task along the nearest demonstration, and \Lthree{} human takeover hands control to the operator. The agent acts on the 3D role positions read out by RoleWorld, and all of them are training-free.
\vspace{-0.2cm}
\paragraph{Task-Role Relations and Memory Bank.}
Since both \Lone{} and \Ltwo{} recover the task by comparing the relative relation with demonstrations, we need to maintain task-role relations from real-time observation and a memory bank built on demonstrations. Specifically, we calculate two relations:
\begin{equation}
  d^{\mathrm{GO}}_t=\mu^{\mathrm{obj}}_t-\mu^{\mathrm{grip}}_t,\qquad
  d^{\mathrm{OT}}_t=\mu^{\mathrm{tgt}}_t-\mu^{\mathrm{obj}}_t
  \label{eq:relations}
\end{equation}
where $d^{\mathrm{GO}}_t$ points from the gripper to the object and governs approaching and grasping, and $d^{\mathrm{OT}}_t$ points from the object to the target and governs transporting and releasing. Both vectors are metric and are compared directly with the relations recorded in the demonstrations.

The agent collects these demonstrated relations and motions from  $\mathcal{D}_{\text{demo}}$ into a memory bank $\mathcal{R}=\{(d^{\mathrm{GO}}_{n,\mathrm{close}},d^{\mathrm{GO}}_{n,\mathrm{held}},d^{\mathrm{OT}}_{n,\mathrm{open}},p^{n}_{1:T_n},a^{n}_{1:T_n})\}_{n=1}^{N}$. For each demonstration $n$, the bank stores three event relations, the grasp relation $d^{\mathrm{GO}}_{n,\mathrm{close}}$ at the closing command, the held relation $d^{\mathrm{GO}}_{n,\mathrm{held}}$ after the closing completes, and the release relation $d^{\mathrm{OT}}_{n,\mathrm{open}}$ before the opening command, together with the end-effector path $p^{n}_{1:T_n}$ and the actions $a^{n}_{1:T_n}$.

\paragraph{Intervention Trigger.}
During the RL rollouts, the agent monitors the progress $v_t=V_\psi(e_0,e_t)$ of the real observations and triggers an intervention when progress stagnates over last $m$ steps or decreases at each of the last $m'$ steps:
\begin{equation}
  z_t=\mathbf{1}\big[v_t-v_{t-m}<\tau_v\big]\lor\mathbf{1}\big[v_{t-i}<v_{t-i-1},\,i<m'\big]
  \label{eq:trigger}
\end{equation}
where $\tau_v$ is the stagnation threshold. Each triggered intervention is handled first by \Lone{}.
\vspace{-0.1cm}
\paragraph{\Lone{}: Progress Recovery.}
\Lone{} attempts to complete the task directly. It computes the required displacement in the mask-depth space and maps it to robot actions. The current task stage determines this displacement, which points toward the demonstrated relation of that stage stored in $\mathcal{R}$. We design four chained skills for this procedure, namely stage recognition, gripper control, motion goal, and action mapping.
\begin{itemize}
  \setlength{\itemsep}{1pt}
  \item \textbf{Stage recognition} sets $\eta_t\in\{\text{approach},\text{carry}\}$. The robot is in carry when the gripper is closed and $d^{\mathrm{GO}}_t$ stays within $\tau_{\text{rel}}$ of a held relation in $\mathcal{R}$ while the end-effector moves, confirmed by the object remaining still relative to the gripper, and in approach otherwise. The gripper moves to restore $d^{\mathrm{GO}}_t$ in approach, and the held object moves to restore $d^{\mathrm{OT}}_t$ in carry.
  
  \item \textbf{Gripper control} closes the gripper when $d^{\mathrm{GO}}_t$ matches a grasp relation $d^{\mathrm{GO}}_{n,\mathrm{close}}$, and opens it in carry when $d^{\mathrm{OT}}_t$ matches a release relation $d^{\mathrm{OT}}_{n,\mathrm{open}}$.
  
  \item \textbf{Motion goal} determines the target relation for tasks with learned gripper control. In approach, the current relation is $d_t=d^{\mathrm{GO}}_t$, and its goal is the mean grasp relation $\bar d=\bar d^{\mathrm{GO}}$ in $\mathcal{R}$. In carry, $d_t=d^{\mathrm{OT}}_t$, and the goal is the mean release relation $\bar d=\bar d^{\mathrm{OT}}$. To reach $\bar d$, the moving role must travel the camera-frame displacement $\Delta_t=d_t-\bar d$, capped at the median displacement $\rho$ of the demonstrations over $h$ steps. For fixed-gripper tasks, we use terminal relation of three closest demonstrations.
  \item \textbf{Action mapping} converts $\Delta_t$ into a robot action. A linear map $J$, fit on $\mathcal{R}$ by least squares, relates $h$ steps of actions to the camera-frame displacement of the moving role, and its pseudo-inverse $J^{+}$ yields the correction
\begin{equation}a^{\mathrm{int}}_t=\mathrm{clip}\big(J^{+}\Delta_t/h\big)
\end{equation}
where $\mathrm{clip}$ scales an action into the action bounds while keeping its direction. The correction is held for $h=4$ steps. Because $J$ absorbs the camera pose and the controller gain, no extrinsic calibration is needed.
\end{itemize}

\paragraph{\Ltwo{}: Safe Fallback.}
\Ltwo{} continues the task along the demonstration in $\mathcal{R}$ whose event relation is nearest to the current one. It interpolates a 3D path from the current end-effector position $p_t$ to the demonstrated path, converts the remaining waypoints into joint targets by inverse kinematics, and tracks them in sequence with the demonstrated gripper commands. \Ltwo{} is executed without certification.

\paragraph{\Lthree{}: Human Takeover.}
As in HIL-SERL, the operator can take over anytime, and \Lthree{} takes the highest authority.

\subsection{Certified Closed-Loop Agentic Intervention}
\label{sec:loop}
Combining RoleWorld and the intervention agent, we build a closed loop in which every \Lone{} correction is certified before execution. Once $z_t=1$, \Lone{} proposes a correction $a^{\mathrm{int}}_t$. RoleWorld applies Eq.~\ref{eq:wm} over its $h$ steps and reads out the imagined progress $\hat v_{t+h}$ and relation $\hat d_{t+h}$ by Eqs.~\ref{eq:imagine} and Eq.~\ref{eq:relations}. The correction is certified if either quantity improves

\begin{equation}
  C_t(a^{\mathrm{int}}_t)=\mathbf{1}\big[\hat v_{t+h}>v_t\big]\lor\mathbf{1}\big[\|\hat d_{t+h}-\bar d\|<\|d_t-\bar d\|\big]
  \label{eq:cert}
\end{equation}

A correction is rejected when neither quantity improves. A certified intervention is executed for its $h$ steps, and \Lone{} repeats this procedure for $N_1$ steps in total. Control then passes to \Ltwo{}, which also takes over as soon as a correction is rejected, and returns to $\pi_\theta$ at the end of the \Ltwo{} path.

\section{Experiment Results}
We conduct real-robot manipulation experiments to answer three key questions: (1) Can TrustIntervene improve task success while reducing human interventions
compared with existing HIL-RL methods (Sec.~\ref{sec4.2})? (2) Does TrustIntervene yield higher intervention quality and efficiency than the open-loop intervention agent (Sec.~\ref{sec4.3})? (3) How does each component contribute to TrustIntervene (Sec.~\ref{sec4.4})?

\begin{table*}[t]
\centering
\caption{\textbf{Real-robot results.} Comparison of the success rate, human intervention rate, and agent intervention rate across real-robot tasks.}
\label{tab:main}
\vspace{0pt}
\small
\setlength{\tabcolsep}{6pt}
\begin{tabular}{>{\raggedright\arraybackslash}p{0.80in}>{\raggedright\arraybackslash}p{1.10in}ccccccc}
\toprule
\textbf{Metric} & \textbf{Method} & \textbf{Pushing} & \textbf{Insertion} & \textbf{Wiping} & \textbf{Pick} & \textbf{Pick \& Place} & \textbf{Assembly} & \textbf{Average} \\
\midrule
 & HIL-SERL & 93.8 & 87.5 & 81.3 & 81.3 & 75.0 & 75.0 & 82.3 \\
 & UniIntervene & 100.0 & 93.8 & 93.8 & 87.5 & 81.3  & 81.3 & 89.6 \\
\rowcolor{oursrow}\cellcolor{white}\multirow{-3}{*}{\textbf{SR (\%) \arrup}} & \textbf{TrustIntervene} & \textbf{100.0} & \textbf{100.0} & \textbf{100.0} & \textbf{93.8} & \textbf{87.5} & \textbf{81.3} & \textbf{93.8} \\
\midrule
 & HIL-SERL & 44.4 & 45.9 & 22.9 & 32.7 & 49.5 & 41.3 & 39.5 \\
 & UniIntervene & 18.4 & 22.1 & 18.8 & 23.5 & 21.0 & 31.5 & 22.6 \\
\rowcolor{oursrow}\cellcolor{white}\multirow{-3}{*}{\textbf{HIR (\%) \arrdn}} & \textbf{TrustIntervene} & \textbf{12.0} & \textbf{11.9} & \textbf{15.6} & \textbf{13.1} & \textbf{10.8} & \textbf{18.1} & \textbf{13.6} \\
\midrule
 & UniIntervene & 30.6 & 32.3 & 25.8 & 31.5 & 34.0 & 32.5 & 31.1 \\
\rowcolor{oursrow}\cellcolor{white} & \textbf{TrustIntervene (\Lone{})} & 4.9 & 27.8 & 11.2 & 13.9 & 17.6 & 13.6 & 14.8 \\
\rowcolor{oursrow}\cellcolor{white}\multirow{-3}{*}{\textbf{Agent IR (\%)}} & \textbf{TrustIntervene (\Ltwo{})} & 33.3 & 8.8 & 25.2 & 7.5 & 15.0 & 27.0 & 19.5 \\
\bottomrule
\end{tabular}
\end{table*}

\begin{figure*}[t]\centering
    \includegraphics[width=16cm]{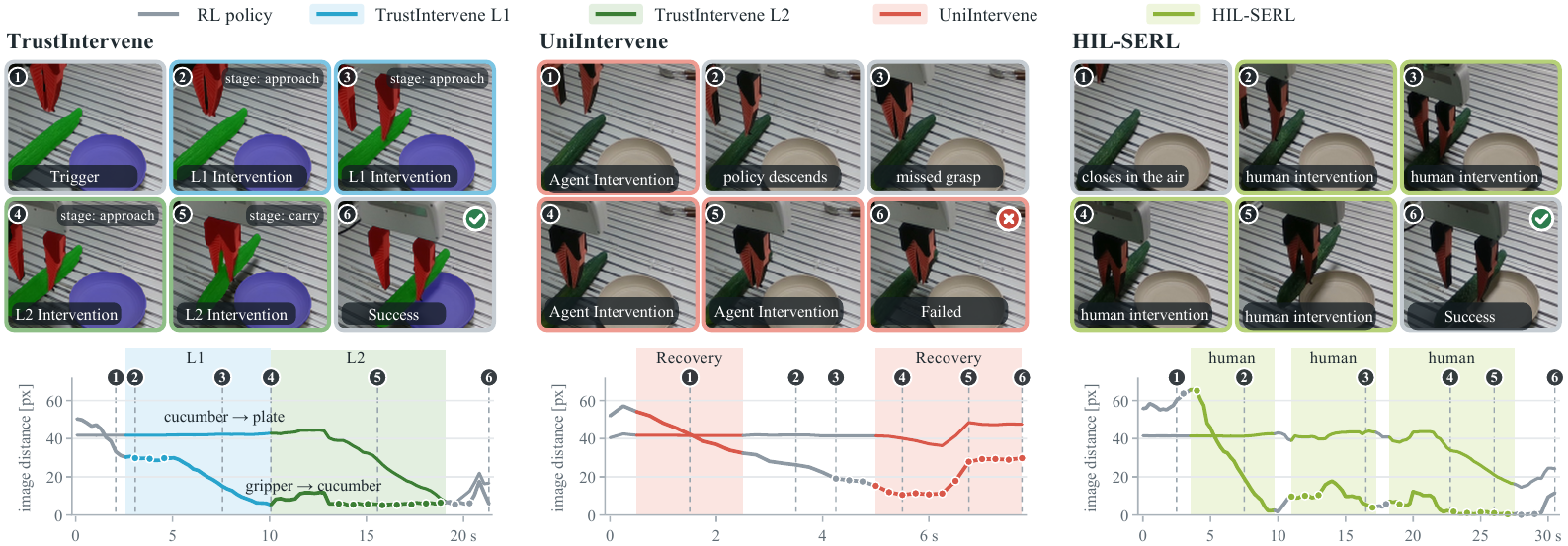}
    \caption{Intervention cases on Pick and Place. For each method, six keyframes of one episode are shown above the gripper-cucumber and cucumber-plate distances in the image over time. The keyframes of TrustIntervene are overlaid with the task-role masks.}
    \label{cases}
\end{figure*} 

\subsection{Experimental Setup}

\paragraph{Real-Robot Benchmark.} 
We evaluate TrustIntervene on six real-world manipulation tasks: Pushing Drawer, Cube Insertion, Wipe Whiteboard, Pick, Pick and Place, and Assembly. All experiments run on a Franka Research 3 platform, with a 3D Spacemouse for human intervention. For each task, we collect 30 demo trajectories and store them in $\mathcal{D}_{\text{demo}}$ for world modeling and early-stage RL stabilization. Implementation details are provided in the Supplement.

\paragraph{Baselines.}
We adopt HIL-SERL~\cite{luo2025precise} and UniIntervene~\cite{deng2026uniintervene} as the primary baselines. HIL-SERL incorporates real-time human intervention trajectories into replay-based off-policy training with the entropy-regularized RLPD objective. UniIntervene replaces the operator with a learning-based intervention agent, which triggers when a learned action value stagnates or degrades. It trains a behavior cloning policy from pre-collected recovery data, driving the robot toward a high-value state retrieved from memory. 

\paragraph{Evaluation Metrics.}
We report three metrics, namely success rate (SR), human intervention rate (HIR), and agent intervention rate (Agent IR). SR and HIR are compared across all three methods, while Agent IR applies only to UniIntervene and TrustIntervene. HIR and Agent IR are the fractions of all interaction steps in a training run executed by the operator and by the intervention agent. HIR measures the human cost of training, and Agent IR measures the share of interaction taken over by the agent. For TrustIntervene, we report Agent IR separately for \Lone{} and \Ltwo{}.

\subsection{Comparisons with the State-of-the-Art}
\label{sec4.2}
Table.~\ref{tab:main} reports results on six tasks. TrustIntervene achieves the highest average SR and the lowest HIR. Compared with HIL-SERL, it reduces HIR by 66\% and raises SR by 11.5\%. UniIntervene also lowers HIR on every task. At a comparable agent share, TrustIntervene further lowers HIR by 40\% relative to UniIntervene. These results show that an intervention agent can replace the operator, but its efficiency decides the benefit. UniIntervene hands nearly one third of all steps to its agent, and the operator still executes more than one fifth of the steps, since an ineffective intervention still ends with the operator, which can be seen in Table.~\ref{tab:takeover}.  TrustIntervene takes a similar share of the steps and leaves the operator only 13.6\%. Intervention efficiency thus matters as much as the intervention rate, which existing open-loop agents overlook.

\subsection{Analysis of Intervention and Visualization}
\label{sec4.3}

\paragraph{Intervention Cases Visualization.}
To compare intervention quality across the three methods, we visualize one Pick and Place episode of each in Fig.~\ref{cases}. All episodes share the same policy failure, in which the gripper closes before reaching the object. We compute two pixel distances each step in the observed image due to the absence of metric 3D in the baselines, \textit{gripper-cucumber} and \textit{cucumber-plate}, which the approach and carry stages reduce, respectively.

In HIL-SERL, the operator reopens the gripper and approaches again, and the two distances fall in stage order over three human takeovers. The recovery policy in UniIntervene is learned from a predefined training set and is effective on the failures covered. Premature closing lies outside it. The gripper stays closed, the \textit{gripper-cucumber} distance falls and then rebounds. A learning-based recovery policy can hardly cover the full failure distribution, and enlarging it only shifts the training cost from the online process to the offline stage. In TrustIntervene, \Lone{} recognizes the approach stage, reopens the gripper, and reduces the first distance. Once no \Lone{} candidate is certified, \Ltwo{} then completes the grasp and the carry along the nearest demonstration, which reduces the second distance. TrustIntervene thus reproduces the human trend with no human effort.


\paragraph{Human Takeover after Interventions.}
Beyond single cases, we measure over all training episodes what agent interventions leave to the operator. The takeover rate is the fraction of episodes in which the operator takes over after an agent intervention, and the takeover share is the fraction of steps that the operator executes in these episodes. In Table~\ref{tab:takeover}, both exceed 37\% for UniIntervene, and TrustIntervene lowers them by 24\% and 38\%.

\paragraph{Intervention Quality and Efficiency.}

\begin{figure}[t]\centering
    \includegraphics[width=8cm]{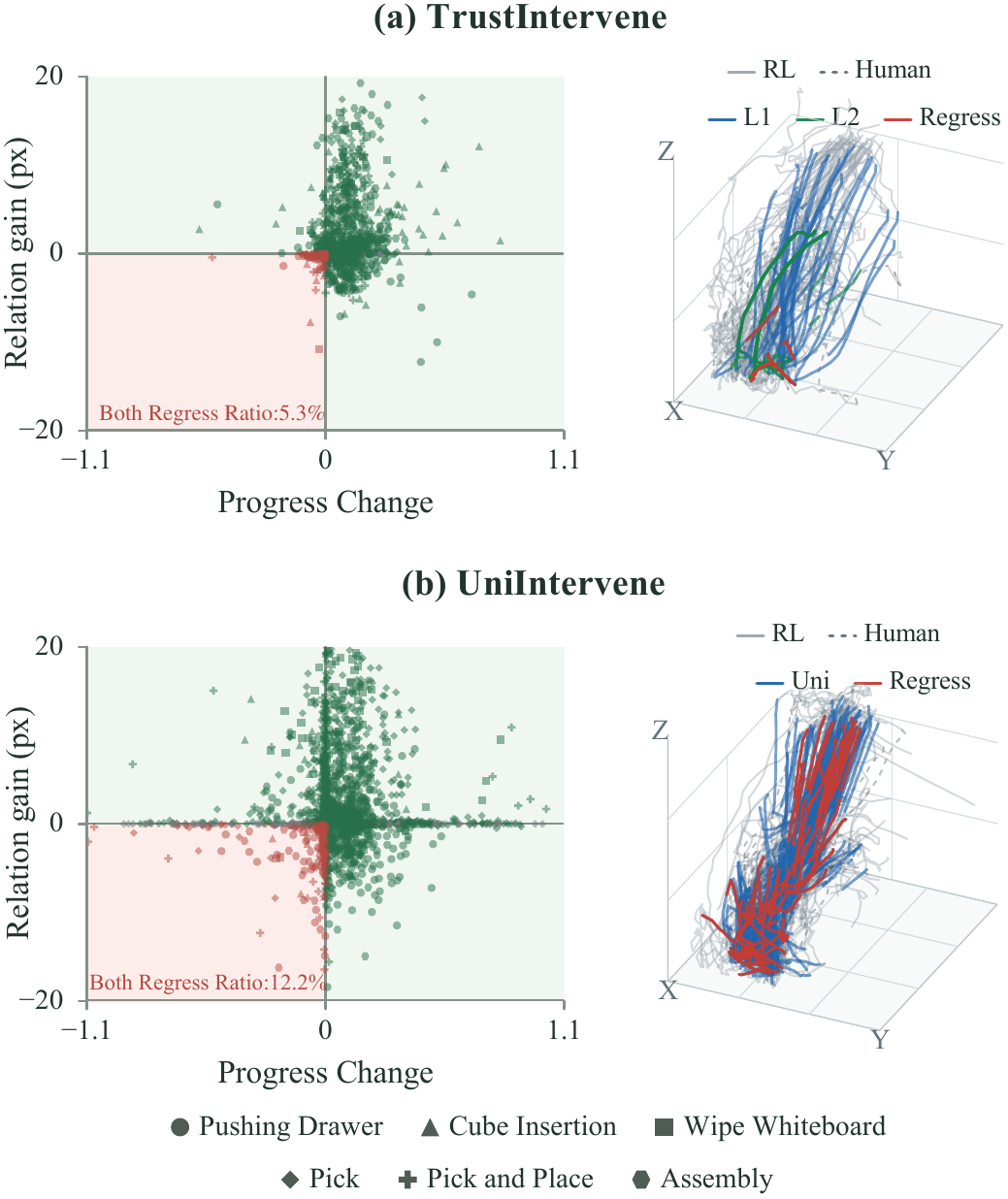}
    \caption{Outcomes of interventions and 3D end-effector paths. Each point is an intervention chunk, placed by its progress and relation gains. Paths with both-regress windows are in red. }
    \label{relations}
\end{figure} 
\vspace{-0.2cm}
\begin{figure*}[t]\centering
    \includegraphics[width=16cm]{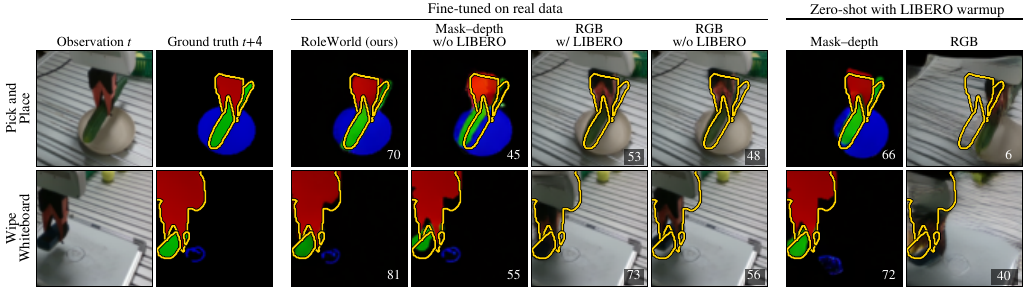}
    \caption{Imagined outcomes of the world-model variants. The corner number is the pixel IoU between prediction and GT.}
    \label{wm_cases}
\end{figure*} 

\begin{table}[t]
\centering
\caption{\textbf{Human takeover after agent interventions.} Both metrics are computed over all training episodes of the six tasks.}
\label{tab:takeover}
\vspace{2pt}
\footnotesize
\begin{tabular*}{\columnwidth}{@{\extracolsep{\fill}}lcc}
\toprule
\textbf{Method} & \textbf{Takeover rate} (\%) \arrdn & \textbf{Takeover share} (\%) \arrdn \\
\midrule
UniIntervene & 37.0 & 37.6 \\
\textbf{TrustIntervene} & \textbf{28.2} & \textbf{23.4} \\
\bottomrule
\end{tabular*}
\end{table}

To examine the interventions behind this gap, we conduct two analyses over all interventions, divided into windows of $K=4$ actions. The first examines the outcome of each window, revealing how often an agent executes interventions that harm the task. For this analysis, we measure progress change and relation gain on real observations. For a window starting at step $t_0$, progress change is $\Delta v=v_{t_0+K}-v_{t_0}$. Relation gain is the reduction in image-plane distance to the demonstrated relation goal, measured in pixels. In \cref{relations}, the windows that worsen both quantities drop from 12.2\% for UniIntervene to 5.3\% for TrustIntervene. An open-loop agent still executes such interventions, so the cost of human supervision is not eliminated but just transferred.

The second examines the path efficiency, revealing how much robot interaction is spent on redundant motion.
We define the path efficiency of a window as
\begin{equation}
\mathrm{PE}=\frac{\lVert p_{t_0+K}-p_{t_0}\rVert}{\sum_{t=t_0}^{t_0+K-1}\lVert p_{t+1}-p_t\rVert}
\label{eq:pe}
\end{equation}
where $p_t$ is the end-effector position at step $t$ given by robot kinematics. A low PE generally indicates back-and-forth motion. Table~\ref{tab:detour} reports the detour rate (the fraction of windows with $\mathrm{PE}<0.5$) and peak retreat. Peak retreat is the 90th percentile of the maximum rise in relation distance above its running minimum within each four-step window. TrustIntervene lowers both averages by more than 70\% relative to UniIntervene, to a level comparable to human interventions.
The two analyses are complementary, since the outcome disregards the path and the path efficiency disregards the direction of motion. Results show that the interventions of TrustIntervene are more efficient in online interaction, in line with the takeover gap in Table~\ref{tab:takeover}.

\providecommand{\pz}{\phantom{0}}
\providecommand{\hr}[1]{\textcolor{gray}{#1}}

\begin{table}[t]
\centering
\caption{\textbf{Detour rate and peak retreat of interventions.} Near-static windows are excluded from the detour rate. Human denotes the human interventions in HIL-SERL as the reference. Bold marks the better intervention agent.}
\label{tab:detour}
\vspace{2pt}
\footnotesize
\renewcommand{\arraystretch}{0.9}
\providecommand{\hr}[1]{\textcolor{gray}{#1}}
\providecommand{\tbd}[1]{\textcolor{red}{#1}}
\setlength{\tabcolsep}{3.9pt}
\begin{tabular}{@{}l c c >{\columncolor{oursrow}}c c c >{\columncolor{oursrow}}c}
\toprule
 & \multicolumn{3}{c}{\textbf{Detour rate (\%)} $\downarrow$} & \multicolumn{3}{c}{\textbf{Peak retreat (px)} $\downarrow$} \\
\cmidrule(lr){2-4}\cmidrule(l){5-7}
\textbf{Task} & \hr{Human} & UniInt. & \textbf{Ours} & \hr{Human} & UniInt. & \textbf{Ours} \\
\midrule
Pushing Drawer  & \hr{0.0} & 14.7 & \textbf{2.2} & \hr{3.7} & 10.1 & \textbf{3.7} \\
Cube Insertion  & \hr{4.8} & 17.5 & \textbf{3.7} & \hr{2.9} & 6.6 & \textbf{2.6} \\
Wipe Whiteboard & \hr{0.0} & \textbf{2.2} & 4.3 & \hr{3.7} & 7.8 & \textbf{1.1} \\
Pick            & \hr{0.0} & 30.6 & \textbf{4.2} & \hr{1.0} & 6.1 & \textbf{0.5} \\
Pick and Place  & \hr{0.0} & 35.0 & \textbf{0.0} & \hr{4.9} & 6.2 & \textbf{0.5} \\
Assembly        & \hr{6.7} & 13.8 & \textbf{12.2} & \hr{3.9} & 4.1 & \textbf{2.9} \\
\midrule
\textbf{Average} & \hr{1.9} & 18.9 & \textbf{4.4} & \hr{3.4} & 6.8 & \textbf{1.9} \\
\bottomrule
\end{tabular}
\end{table}

\begin{table}[t]
\centering
\caption{\textbf{World model ablation on real-robot rollouts.} Pos. is the pixel distance between the imagined and real role centroids. Dir.\ is the cosine between imagined and real displacements, and $\Delta$PSNR is the PSNR lost when the action is reversed.}
\label{tab:wm_ablation}
\footnotesize
\setlength{\tabcolsep}{2.2pt}
\begin{tabular}{lc cc cc cc}
\toprule
 & LIBERO & \multicolumn{2}{c}{Appearance} & \multicolumn{2}{c}{Geometry} & \multicolumn{2}{c}{Action}\\
\cmidrule(lr){3-4}\cmidrule(lr){5-6}\cmidrule(lr){7-8}
Space & warm-up & PSNR$\uparrow$ & LPIPS$\downarrow$ & Pos.$\downarrow$ & IoU$\uparrow$ & Dir.$\uparrow$ & $\Delta$PSNR$\uparrow$\\
 & & (dB) & & (px) & (\%) & & (dB)\\
\midrule

RGB & $\times$ & 24.58 & 0.085 & 4.24 & 68.3 & 0.48 & 0.79 \\
RGB & \checkmark & 25.11 & 0.073 & 3.47 & 72.9 & 0.73 & 1.42 \\
Mask--depth & $\times$ & 24.98 & 0.083 & 4.49 & 66.0 & 0.52 & 0.84 \\
\textbf{Mask--depth} & \checkmark & \textbf{26.43} & \textbf{0.062} & \textbf{2.99} & \textbf{75.3} & \textbf{0.88} & \textbf{2.28} \\
\bottomrule
\end{tabular}
\end{table}

\begin{table}[t]
\centering
\caption{\textbf{Component ablation on Insertion.} We performed independent ablation of three components.}
\label{tab:ablation}
\vspace{2pt}
\footnotesize
\renewcommand{\arraystretch}{0.9}
\setlength{\tabcolsep}{0pt}
\begin{tabular*}{\columnwidth}{@{\extracolsep{\fill}}lccc@{}}
\toprule
\textbf{Method} & \textbf{SR} (\%) \arrup & \textbf{HIR} (\%) \arrdn & \textbf{Peak retreat} (px) \arrdn \\
\midrule
\textbf{TrustIntervene} & 100.0 & 11.9 & 2.6 \\
\quad w/o Certification & 100.0 & 20.8 & 4.2 \\
\quad w/o \Lone{} & 18.8 & 14.5 & 2.2 \\
\quad w/o \Ltwo{} & 87.5 & 23.3 & 3.7 \\
\bottomrule
\end{tabular*}
\end{table}

\subsection{Ablation Study}
\label{sec4.4}
\paragraph{Ablations for World Modeling.}
Table.~\ref{tab:wm_ablation} ablates two designs of RoleWorld, the mask--depth space and the LIBERO warm-up. We evaluate all six metrics on transitions recorded during online RL training on 6 tasks.
RoleWorld predicts the task roles with an IoU of 75.3\% and follows actions more closely. The imagined motion aligns with the real one at 0.88 cosine similarity, and its $\Delta$PSNR reaches 2.28\,dB, compared with at most 1.42\,dB for the other variants.
The warm-up helps in both spaces, but it raises $\Delta$PSNR by 1.44\,dB in mask-depth and only 0.63\,dB in RGB.
A model that is sensitive to the action can separate a correction from its opposite, which is what certification requires. Masks and metric depth abstract away appearance and thus bridge simulation and reality, as Fig.~\ref{wm_cases} illustrates.
\paragraph{Component Ablation.}

\begin{table}[t]
\centering
\footnotesize
\caption{\textbf{Certification accuracy on Insertion.} Certification is applied post hoc to windows executed without it. Harmful means both progress and relation regress. TPR and FPR are the rejected fractions of harmful and harmless windows.}
\label{tab:cert_acc}
\begin{tabular*}{\linewidth}{@{\extracolsep{\fill}}lccc@{}}
\toprule
Agent & Harmful (\%) & TPR (\%) $\uparrow$ & FPR (\%) $\downarrow$ \\
\midrule
UniIntervene   & 16.7 & 69 & 26 \\
Ours w/o Cert. & 7.7  & 85 & 11 \\
\bottomrule
\end{tabular*}
\end{table}
\vspace{-0.4cm}
We ablate each component on Cube Insertion to identify the source of the improvements of TrustIntervene. Every variant is trained for the same time as the full method. Without certification, every \Lone{} correction is executed. Without \Lone{}, \Ltwo{} handles every trigger. Without \Ltwo{}, control returns to $\pi_\theta$ after \Lone{}.

\Cref{tab:ablation} summarizes the results. Removing certification raises training HIR from 11.9\% to 20.8\% and peak retreat from 2.6 to 4.2\,px. Removing \Ltwo{} increases HIR to 23.3\% and peak retreat to 3.7\,px, while reducing SR to 87.5\%. Removing \Lone{} causes the largest SR drop, to 18.8\%, although HIR and peak retreat remain low. Without \Lone{}, every trigger is resolved by \Ltwo{}, which executes along the demonstrations. The collected data thus stay close to $\mathcal{D}_{\text{demo}}$ and contain few corrections at the failure states of the policy. \Lone{} therefore supplies the in-place corrections that the policy learns from, while certification and \Ltwo{} reduce the load on the operator.

Table.~\ref{tab:cert_acc} tests whether certification separates harmful from harmless interventions. Applied post hoc to interventions executed without certification, RoleWorld rejects 85\% of our harmful windows and only 11\% of the harmless ones. On UniIntervene, it rejects 69\% and 26\%. Certification thus also separates the harmful windows of an agent it was not designed for, and the training-free hierarchy already produces fewer harmful windows before certification.
\vspace{-0.1cm}

\section{Conclusion}

In this paper, we propose TrustIntervene, a closed-loop agentic intervention framework that certifies the intervention before execution in real-robot RL. RoleWorld imagines the outcome of each correction in a mask-depth space of task roles and reads out the task progress and the task-role relations. A correction is rejected only when both readouts regress, and the training-free hierarchy then falls back to demonstrated motion, with the operator as the last resort. On six real-robot tasks, TrustIntervene achieves the highest success rate and the lowest human intervention rate on average, with fewer harmful interventions, detours, and subsequent human takeovers than an open-loop agent. Intervention quality thus deserves the same attention as intervention rate in agentic real-robot RL.


{
    \small
    \bibliographystyle{ieeenat_fullname}
    \bibliography{main}

@String(CVPR= {IEEE Conf. Comput. Vis. Pattern Recog.})

@String(ICLR = {Int. Conf. Learn. Represent.})

@String(CVPR  = {CVPR})

@String(ICLR  = {ICLR})

@article{lei2025rl,
  title={Rl-100: Performant robotic manipulation with real-world reinforcement learning},
  author={Lei, Kun and Li, Huanyu and Yu, Dongjie and Wei, Zhenyu and Guo, Lingxiao and Jiang, Zhennan and Wang, Ziyu and Liang, Shiyu and Xu, Huazhe},
  journal={arXiv preprint arXiv:2510.14830},
  year={2025}
}

@inproceedings{luo2024serl,
  title={Serl: A software suite for sample-efficient robotic reinforcement learning},
  author={Luo, Jianlan and Hu, Zheyuan and Xu, Charles and Tan, You Liang and Berg, Jacob and Sharma, Archit and Schaal, Stefan and Finn, Chelsea and Gupta, Abhishek and Levine, Sergey},
  booktitle={2024 IEEE International Conference on Robotics and Automation (ICRA)},
  pages={16961--16969},
  year={2024},
  organization={IEEE}
}

@article{luo2025precise,
  title={Precise and dexterous robotic manipulation via human-in-the-loop reinforcement learning},
  author={Luo, Jianlan and Xu, Charles and Wu, Jeffrey and Levine, Sergey},
  journal={Science Robotics},
  volume={10},
  number={105},
  pages={eads5033},
  year={2025},
  publisher={American Association for the Advancement of Science}
}

@article{deng2026e2hil,
  title={E2HiL: Entropy-Guided Sample Selection for Efficient Real-World Human-in-the-Loop Reinforcement Learning},
  author={Deng, Haoyuan and Lin, Yudong and Xue, Yuanjiang and Du, Haoyang and Wang, Qianzhun and Zhou, Boyang and Wu, Zhenyu and Wang, Ziwei},
  journal={IEEE Robotics and Automation Letters},
  year={2026},
  publisher={IEEE}
}

@inproceedings{liu2026one,
  title={One demonstration is enough for real-world robotic reinforcement learning},
  author={Liu, Yuwan and Yu, Hongze and Liu, Song and Wang, Yuhan and Zhang, Junge and Yang, Yaodong and Chen, Yuanpei and Zhang, Ceyao},
  booktitle={European Conference on Computer Vision},
  pages={38--53},
  year={2026},
  organization={Springer}
}

@article{lin2026uniintervene++,
  title={UniIntervene++: An Adaptive Intervention Agent for Efficient Real-World Reinforcement Learning},
  author={Lin, Yudong and Deng, Haoyuan and Yuan, Zhuoxuan and Yang, Zaijia and Xue, Yuanjiang and Wang, Ziwei},
  journal={arXiv preprint arXiv:2610.03620},
  year={2026}
}

@inproceedings{deng2026uniintervene,
  title={UniIntervene: Agentic Intervention for Efficient Real-World Reinforcement Learning},
  author={Deng, Haoyuan and Gao, Yitong and Lin, Yudong and Liu, Haichao and Wu, Zhenyu and Wang, Ziwei},
  booktitle={Conference on Robot Learning (CoRL)},
  year={2026}
}

@inproceedings{kelly2019hg,
  title={Hg-dagger: Interactive imitation learning with human experts},
  author={Kelly, Michael and Sidrane, Chelsea and Driggs-Campbell, Katherine and Kochenderfer, Mykel J},
  booktitle={2019 International Conference on Robotics and Automation (ICRA)},
  pages={8077--8083},
  year={2019},
  organization={IEEE}
}

@inproceedings{ross2011reduction,
  title={A reduction of imitation learning and structured prediction to no-regret online learning},
  author={Ross, St{\'e}phane and Gordon, Geoffrey and Bagnell, Drew},
  booktitle={Proceedings of the fourteenth international conference on artificial intelligence and statistics},
  pages={627--635},
  year={2011},
  organization={JMLR Workshop and Conference Proceedings}
}

@inproceedings{ball2023efficient,
  title={Efficient online reinforcement learning with offline data},
  author={Ball, Philip J and Smith, Laura and Kostrikov, Ilya and Levine, Sergey},
  booktitle={International Conference on Machine Learning},
  pages={1577--1594},
  year={2023},
  organization={PMLR}
}

@article{liu2026hil,
  title={HiL-ResRL: A Model-Agnostic Finetuning Adapter via Human-in-the-loop Residual Reinforcement Learning},
  author={Liu, Jingyi and Mai, Zhaohong and He, ShunSen and Ren, Hang and Wang, Chao and Zhou, Shunbo and Wu, XiaoDong and Zhang, Heng},
  journal={arXiv preprint arXiv:2606.22860},
  year={2026}
}

@article{xiao2026rove,
  title={ROVE: Unlocking Human Interventions for Humanoid Manipulation via Reinforcement Learning},
  author={Xiao, Wei and Tang, Weiliang and Ge, Yuying and Zhou, Hui and Mu, Yao and Zhang, Li and Ge, Yixiao},
  journal={arXiv preprint arXiv:2606.17011},
  year={2026}
}

@inproceedings{luo2024rlif,
  title={Rlif: Interactive imitation learning as reinforcement learning},
  author={Luo, Jianlan and Dong, Perry and Zhai, Yuexiang and Ma, Yi and Levine, Sergey},
  booktitle={International Conference on Learning Representations},
  volume={2024},
  pages={36329--36351},
  year={2024}
}

@inproceedings{liu2026preference,
  title={Preference-Calibrated Human-in-the-Loop Reinforcement Learning for Robotic Manipulation},
  author={Liu, Zeyi and Liu, Guangyao and Qu, Yinuo and Xue, Yuquan and Jia, Bofang and Yang, Chunhua and Gui, Weihua and Huang, Keke and Wang, Ziwei},
  booktitle={Conference on Robot Learning (CoRL)},
  year={2026}
}

@article{wu2026flowpro,
  title={FlowPRO: Reward-Free Reinforced Fine-Tuning of Flow-Matching VLAs via Proximalized Preference Optimization},
  author={Wu, Yihao and Zhang, He and Tan, Junbo and Wang, Xueqian and Zhang, Zhengyou},
  journal={arXiv preprint arXiv:2606.05468},
  year={2026}
}

@article{zhao2026bee,
  title={BEE: Intervention-Adaptive Real-World Reinforcement Learning with Vision-Language-Action Models},
  author={Zhao, Weihui and Yan, Xiaohan and Wan, Zunian and Du, Xuan and Chi, Zhaozhan and Mao, Jianbo and Wu, Ruipu and Yang, Rushuai and Li, Houlin and Yang, Shukai and others},
  journal={arXiv preprint arXiv:2609.27450},
  year={2026}
}

@article{zhao2025real,
  title={Real-world reinforcement learning from suboptimal interventions},
  author={Zhao, Yinuo and Jin, Huiqian and Jiang, Lechun and Zhang, Xinyi and Wu, Kun and Ren, Pei and Xu, Zhiyuan and Che, Zhengping and Sun, Lei and Wu, Dapeng and others},
  journal={arXiv preprint arXiv:2512.24288},
  year={2025}
}

@article{liu2025robot,
  title={Robot learning on the job: Human-in-the-loop autonomy and learning during deployment},
  author={Liu, Huihan and Nasiriany, Soroush and Zhang, Lance and Bao, Zhiyao and Zhu, Yuke},
  journal={The International Journal of Robotics Research},
  volume={44},
  number={10-11},
  pages={1727--1742},
  year={2025},
  publisher={Sage Publications, Sage UK: London, England}
}

@article{xie2022ask,
  title={When to ask for help: Proactive interventions in autonomous reinforcement learning},
  author={Xie, Annie and Tajwar, Fahim and Sharma, Archit and Finn, Chelsea},
  journal={Advances in Neural Information Processing Systems},
  volume={35},
  pages={16918--16930},
  year={2022}
}

@InProceedings{pmlr-v267-cai25e,
  title = 	 {Robot-Gated Interactive Imitation Learning with Adaptive Intervention Mechanism},
  author =       {Cai, Haoyuan and Peng, Zhenghao and Zhou, Bolei},
  booktitle = 	 {Proceedings of the 42nd International Conference on Machine Learning},
  pages = 	 {6243--6256},
  year = 	 {2025}
}

@InProceedings{pmlr-v164-hoque22a,
  title = 	 {ThriftyDAgger: Budget-Aware Novelty and Risk Gating for Interactive Imitation Learning},
  author =       {Hoque, Ryan and Balakrishna, Ashwin and Novoseller, Ellen and Wilcox, Albert and Brown, Daniel S. and Goldberg, Ken},
  booktitle = 	 {Proceedings of the 5th Conference on Robot Learning},
  pages = 	 {598--608},
  year = 	 {2022}
}

@article{thananjeyan2021recovery,
  title={Recovery rl: Safe reinforcement learning with learned recovery zones},
  author={Thananjeyan, Brijen and Balakrishna, Ashwin and Nair, Suraj and Luo, Michael and Srinivasan, Krishnan and Hwang, Minho and Gonzalez, Joseph E and Ibarz, Julian and Finn, Chelsea and Goldberg, Ken},
  journal={IEEE Robotics and Automation Letters},
  volume={6},
  number={3},
  pages={4915--4922},
  year={2021},
  publisher={IEEE}
}

@INPROCEEDINGS{li2026failure,
  author={Li, Huanyu and Lei, Kun and Zang, Sheng and Hu, Kaizhe and Liang, Yongyuan and An, Bo and Li, Xiaoli and Xu, Huazhe},
  booktitle={2026 IEEE International Conference on Robotics and Automation (ICRA)}, 
  title={Failure-Aware RL: Reliable Offline-to-Online Reinforcement Learning with Self-Recovery for Real-World Manipulation}, 
  year={2026},
  pages={6589-6596}}

@inproceedings{liu2024multi,
  title     = {{Multi-Task Interactive Robot Fleet Learning with Visual World Models}},
  author    = {Huihan Liu and Yu Zhang and Vaarij Betala and Evan Zhang and James Liu and Crystal Ding and Yuke Zhu},
  booktitle = {Conference on Robot Learning (CoRL)},
  year      = {2024}
}

@inproceedings{eysenbach2018leave,
  title     = {{Leave no Trace: Learning to Reset for Safe and Autonomous Reinforcement Learning}},
  author    = {Benjamin Eysenbach and Shixiang Gu and Julian Ibarz and Sergey Levine},
  booktitle = {International Conference on Learning Representations (ICLR)},
  year      = {2018}
}

@inproceedings{sharma2022state,
  title     = {{A State-Distribution Matching Approach to Non-Episodic Reinforcement Learning}},
  author    = {Archit Sharma and Rehaan Ahmad and Chelsea Finn},
  booktitle = {International Conference on Machine Learning (ICML)},
  year      = {2022}
}

@inproceedings{dai2025racer,
  title     = {{RACER: Rich Language-Guided Failure Recovery Policies for Imitation Learning}},
  author    = {Yinpei Dai and Jayjun Lee and Nima Fazeli and Joyce Chai},
  booktitle = {IEEE International Conference on Robotics and Automation (ICRA)},
  year      = {2025}
}

@inproceedings{zhao2026flare,
  title     = {{FLARE: A Failure-Aware Framework for Autonomous Correction and Recovery in Visual-Language Robotic Manipulation}},
  author    = {Ganlong Zhao and Zijia Tang and Xingping Chen and Zhanghui Kuang and Ye Tian and Guanbin Li},
  booktitle = {IEEE/CVF Conference on Computer Vision and Pattern Recognition (CVPR)},
  year      = {2026}
}

@inproceedings{zeng2026diagnose,
  title     = {{Diagnose, Correct, and Learn from Manipulation Failures via Visual Symbols}},
  author    = {Xianchao Zeng and Xinyu Zhou and Youcheng Li and Jiayou Shi and Tianle Li and Liangming Chen and Lei Ren and Yong-Lu Li},
  booktitle = {IEEE/CVF Conference on Computer Vision and Pattern Recognition (CVPR)},
  year      = {2026}
}

@inproceedings{gao2025out,
  title={Out-of-distribution recovery with object-centric keypoint inverse policy for visuomotor imitation learning},
  author={Gao, George Jiayuan and Li, Tianyu and Figueroa, Nadia},
  booktitle={2025 IEEE/RSJ International Conference on Intelligent Robots and Systems (IROS)},
  pages={9816--9828},
  year={2025},
  organization={IEEE}
}

@inproceedings{huang2024rekep,
  title     = {{ReKep: Spatio-Temporal Reasoning of Relational Keypoint Constraints for Robotic Manipulation}},
  author    = {Wenlong Huang and Chen Wang and Yunzhu Li and Ruohan Zhang and Li Fei-Fei},
  booktitle = {Conference on Robot Learning (CoRL)},
  year      = {2024}
}

@inproceedings{agia2024unpacking,
  title     = {{Unpacking Failure Modes of Generative Policies: Runtime Monitoring of Consistency and Progress}},
  author    = {Christopher Agia and Rohan Sinha and Jingyun Yang and Zi-ang Cao and Rika Antonova and Marco Pavone and Jeannette Bohg},
  booktitle = {Conference on Robot Learning (CoRL)},
  year      = {2024}
}

@article{chen2026accelerating,
  title   = {{Accelerating Robotic Reinforcement Learning with Agent Guidance}},
  author  = {Haojun Chen and Zili Zou and Chengdong Ma and Yaoxiang Pu and Haotong Zhang and Yuanpei Chen and Yaodong Yang},
  journal = {arXiv preprint arXiv:2602.11978},
  year    = {2026}
}

@article{liu2023libero,
  title={Libero: Benchmarking knowledge transfer for lifelong robot learning},
  author={Liu, Bo and Zhu, Yifeng and Gao, Chongkai and Feng, Yihao and Liu, Qiang and Zhu, Yuke and Stone, Peter},
  journal={Advances in Neural Information Processing Systems},
  volume={36},
  pages={44776--44791},
  year={2023}
}

@inproceedings{cheng2024putting,
  title={Putting the object back into video object segmentation},
  author={Cheng, Ho Kei and Oh, Seoung Wug and Price, Brian and Lee, Joon-Young and Schwing, Alexander},
  booktitle={2024 IEEE/CVF Conference on Computer Vision and Pattern Recognition (CVPR)},
  pages={3151--3161},
  year={2024},
  organization={IEEE}
}

@inproceedings{ravi2025sam,
  title={Sam 2: Segment anything in images and videos},
  author={Ravi, Nikhila and Gabeur, Valentin and Hu, Yuan-Ting and Hu, Ronghang and Ryali, Chaitanya and Ma, Tengyu and Khedr, Haitham and R{\"a}dle, Roman and Rolland, Chloe and Gustafson, Laura and others},
  booktitle={International Conference on Learning Representations},
  volume={2025},
  pages={28085--28128},
  year={2025}
}

@article{ali2025world,
  title={World simulation with video foundation models for physical ai},
  author={Ali, Arslan and Bai, Junjie and Bala, Maciej and Balaji, Yogesh and Blakeman, Aaron and Cai, Tiffany and Cao, Jiaxin and Cao, Tianshi and Cha, Elizabeth and Chao, Yu-Wei and others},
  journal={arXiv preprint arXiv:2511.00062},
  year={2025}
}

@inproceedings{rss2025_conrftareinforce,
  title = {ConRFT: A Reinforced Fine-tuning Method for VLA Models via Consistency Policy},
  author = {Yuhui Chen and Shuai Tian and Shugao Liu and Yingting Zhou and Haoran Li and Dongbin Zhao},
  booktitle = {RSS 2025},
  year = {2025}
}

@inproceedings{xu2026rl,
  title={RL Token: Bootstrapping Online RL with Vision-Language-Action Models},
  author={Xu, Charles and Springenberg, Jost Tobias and Equi, Michael and Amin, Ali and Esmail, Adnan and Levine, Sergey and Ke, Liyiming},
  booktitle={Conference on Robot Learning (CoRL)},
  year={2026}
}

@article{lou2026mask,
  title={Mask World Model: Predicting What Matters for Robust Robot Policy Learning},
  author={Lou, Yunfan and Chi, Xiaowei and Zhang, Xiaojie and Qian, Zezhong and Li, Chengxuan and Zhang, Rongyu and Lyu, Yaoxu and Song, Guoyu and Fu, Chuyao and Xu, Haoxuan and others},
  journal={arXiv preprint arXiv:2604.19683},
  year={2026}
}
}

\clearpage
\appendix
\renewcommand{\thepage}{S\arabic{page}}
\setcounter{figure}{0}
\renewcommand{\thefigure}{S\arabic{figure}}
\clearpage
\setcounter{page}{1}
\setcounter{table}{0}
\renewcommand{\thetable}{S\arabic{table}}
\setcounter{equation}{0}
\renewcommand{\theequation}{S\arabic{equation}}
\renewcommand{\theHequation}{S\arabic{equation}}
\setlength{\textfloatsep}{8pt plus 1pt minus 1pt}
\setlength{\intextsep}{8pt plus 1pt minus 1pt}
\setlength{\dbltextfloatsep}{8pt plus 1pt minus 1pt}
\setlength{\dblfloatsep}{8pt plus 1pt minus 1pt}
\captionsetup{skip=4pt}
\raggedbottom
\setcounter{dbltopnumber}{1}
\renewcommand{\dbltopfraction}{.88}

\section*{Appendix}
\section{Video Demo}
\label{sec:supp:video}

The video compares RoleWorld predictions with real observations and follows an intervention from \Lone{} to \Ltwo{} during Cube Insertion. It also shows retrospective certification of recorded corrections and labels the active controller in selected training episodes.

\section{Tasks and Experimental Protocol}
\label{sec:supp:tasks}

\begin{figure}[!b]
    \centering
    \includegraphics[height=.62\linewidth]{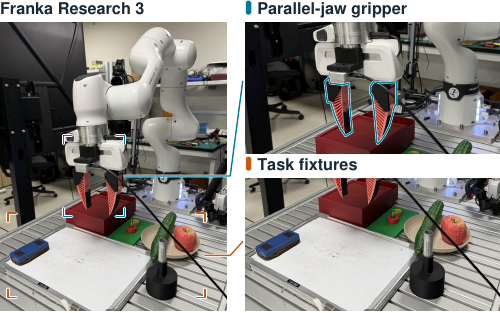}
    \caption{Franka arm, parallel-jaw gripper, and task fixtures.}
    \label{fig:supp:workstation}
\end{figure}

\subsection{Robot Platform}
\label{sec:supp:platform}
The Franka Research~3 carries a Franka Hand gripper and a wrist-mounted RealSense D405. A fixed RealSense D435 provides the side view (Fig.~\ref{fig:supp:workstation}). Both cameras provide color-aligned depth, and the arm estimates external wrench from joint torques. The operator can override the active controller with a SpaceMouse through HIL-SERL~\cite{luo2025precise}.

\begin{figure}[!t]
    \centering
    \includegraphics[height=.60\linewidth]{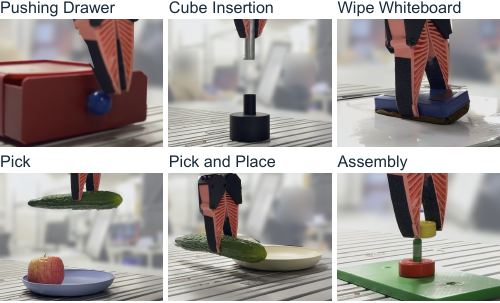}
    \caption{The six real-robot manipulation tasks.}
    \label{fig:supp:taskoverview}
\end{figure}

\subsection{Task Descriptions}
\label{sec:supp:taskdescriptions}
The tasks in Fig.~\ref{fig:supp:taskoverview} follow the order of Table~\ref{tab:main}.

\begin{itemize}[leftmargin=1.15em, labelsep=0.4em, itemsep=3pt, topsep=2pt, parsep=0pt, partopsep=0pt]
    \item \textbf{Pushing Drawer.} The red drawer starts partially open.
    The robot brings its gripper to the blue knob and pushes along the sliding axis until the drawer closes.

    \item \textbf{Cube Insertion.} The gripper holds a metal insert above a black socket.
    It centers the tip over the opening and lowers the insert until it seats inside the socket.

    \item \textbf{Wipe Whiteboard.} The robot lowers an eraser onto the marked board.
    It maintains contact as it sweeps the eraser across the ink until the mark disappears.

    \item \textbf{Pick.} A cucumber and an apple lie on the same shallow plate.
    The robot grasps the cucumber and lifts it clear of the plate, leaving the apple in place.

    \item \textbf{Pick and Place.} The robot lifts a cucumber from the tabletop and carries it over an empty plate.
    It lowers the cucumber onto the plate and opens the gripper.

    \item \textbf{Assembly.} The robot picks up the yellow ring beside the upright peg.
    It fits the ring over the tip and slides it down until it rests on the red ring at the base.
\end{itemize}

\section{Implementation Details}
\label{sec:supp:impl}

\subsection{RoleWorld}
\label{sec:supp:impl:wm}

\paragraph{Data.}
In LIBERO, we restore each recorded simulator state and render instance masks and metric depth from the agent and wrist views. Each task's goal predicate identifies the roles. On the robot, SAM~2~\cite{ravi2025sam} segments reference frames for each task. Cutie~\cite{cheng2024putting} retains these frames in memory and propagates their masks. We fill depth gaps using a calibrated background, per-episode memories of static objects and the gripper, and interpolation within each role. A temporal filter suppresses flicker. The same pipeline runs in a separate process during online RL. Before VAE encoding, we scale the metric depth in $X_t$ by a fixed range for each camera.

For time-reversal augmentation, we select four-step windows with constant gripper opening in which the object moves rigidly with the gripper. Each reverse translation command comes from the measured end-effector displacement at that step. Pushing Drawer and Wipe Whiteboard contribute only forward training windows. For the reverse-prediction evaluation in Sec.~\ref{sec:supp:reversal}, these tasks are eligible only while the drawer position or visible ink mask, respectively, remains stable.

\begin{table*}[t]
    \centering
    \begin{minipage}[c]{.64\textwidth}
        \caption{\textbf{Mean action counts during training.} For operator counts, we select runs closest to the intervention rates in Table~\ref{tab:main} and include all completed episodes, even those with zero operator actions. The length columns pool successful training episodes, including assisted successes. The last row averages the six tasks equally.}
        \label{tab:supp:steps}
        \centering\footnotesize
        \setlength{\tabcolsep}{1.3pt}

        \begin{tabular*}{\linewidth}{@{}l@{\extracolsep{\fill}}cccccc@{}}
            \toprule
            & \multicolumn{3}{c}{Operator steps per episode} & \multicolumn{3}{c}{Steps per successful episode} \\
            \cmidrule(lr){2-4}\cmidrule(l){5-7}
            Task & HIL-SERL & UniIntervene & TrustIntervene & HIL-SERL & UniIntervene & TrustIntervene \\
            \midrule
            Pushing Drawer   & 29.13 &  6.74 &  4.83 & 67.45 & 44.16 & 42.00 \\
            Cube Insertion   & 32.29 &  7.65 &  3.71 & 67.37 & 36.14 & 28.33 \\
            Wipe Whiteboard  & 16.46 &  8.71 & 10.68 & 77.90 & 45.14 & 47.42 \\
            Pick             & 14.92 & 11.78 &  7.92 & 51.92 & 65.16 & 51.87 \\
            Pick and Place   & 33.51 & 12.74 &  8.57 & 95.83 & 89.15 & 85.11 \\
            Assembly         & 25.50 & 17.15 & 15.49 & 76.18 & 66.31 & 68.35 \\
            \midrule
            Average          & 25.30 & 10.80 &  8.53 & 72.78 & 57.68 & 53.85 \\
            \bottomrule
        \end{tabular*}
    \end{minipage}\hfill
    \begin{minipage}[c]{.34\textwidth}
        \centering
        \captionsetup{type=figure}
        \includegraphics[width=.82\linewidth]{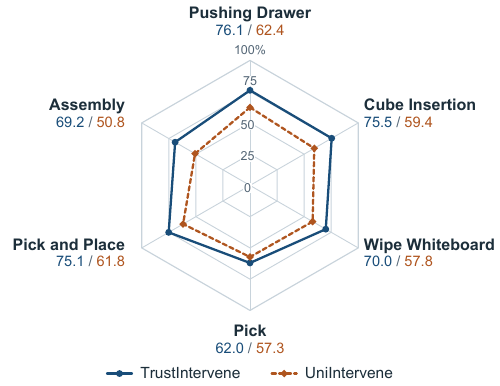}
        \caption{\textbf{Agent share of intervention actions.} Each pair gives $\eta$ for TrustIntervene and UniIntervene, in that order.}
        \label{fig:supp:agentsteps}
    \end{minipage}
\end{table*}
\begin{figure*}[t]
    \centering
    \includegraphics[width=\linewidth]{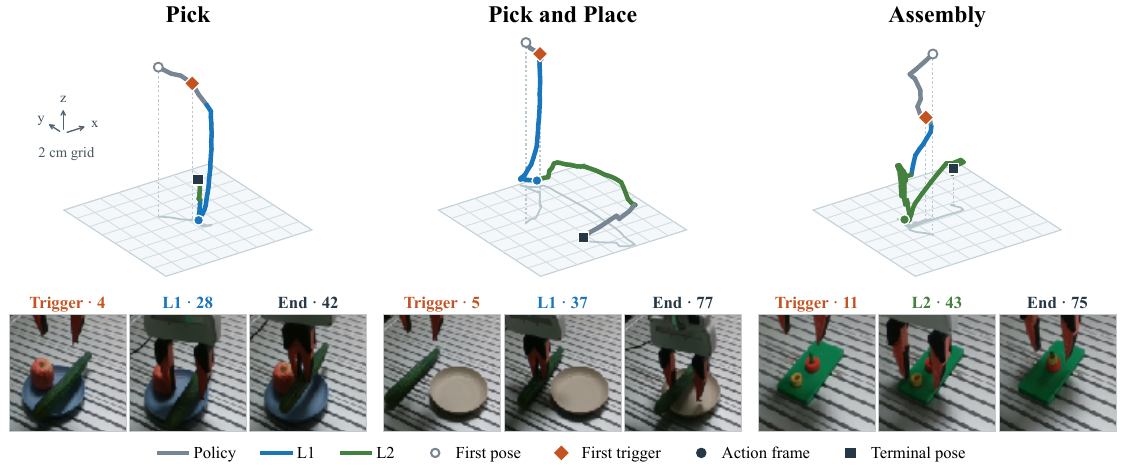}
    \caption{\textbf{3D end-effector trajectories during recovery.} Colors identify the controller along each path. The three camera frames below each path show the trigger, a marked intervention step, and the final pose.}\label{fig:supp:interventionpaths}
    \vspace{4pt}
    \includegraphics[width=\linewidth]{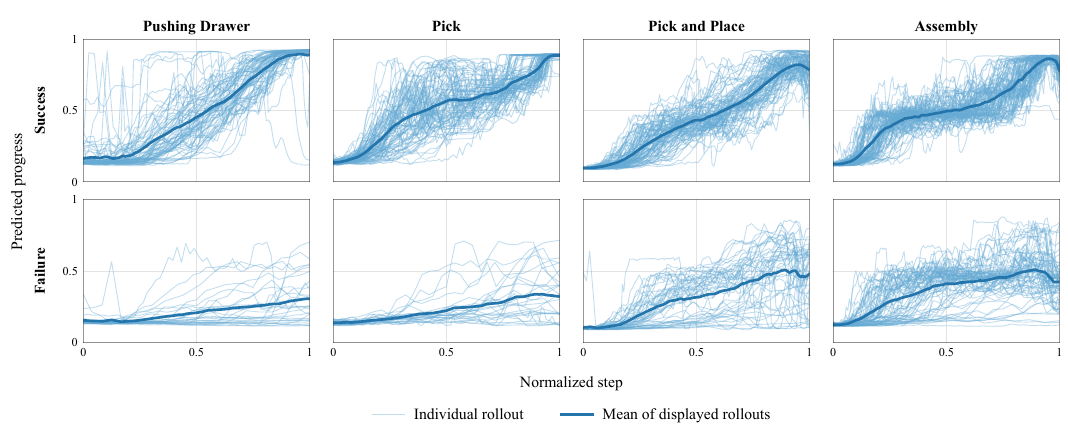}
    \caption{\textbf{Predicted progress in successful and failed episodes.} Bold lines average the displayed trajectories at each normalized step. The Pushing Drawer and Pick failure panels show only trajectories whose maximum predicted progress is at most 0.75.}\label{fig:supp:progressprofiles}
\end{figure*}

\begin{figure*}[t]
    \centering
    \includegraphics[width=.92\linewidth]{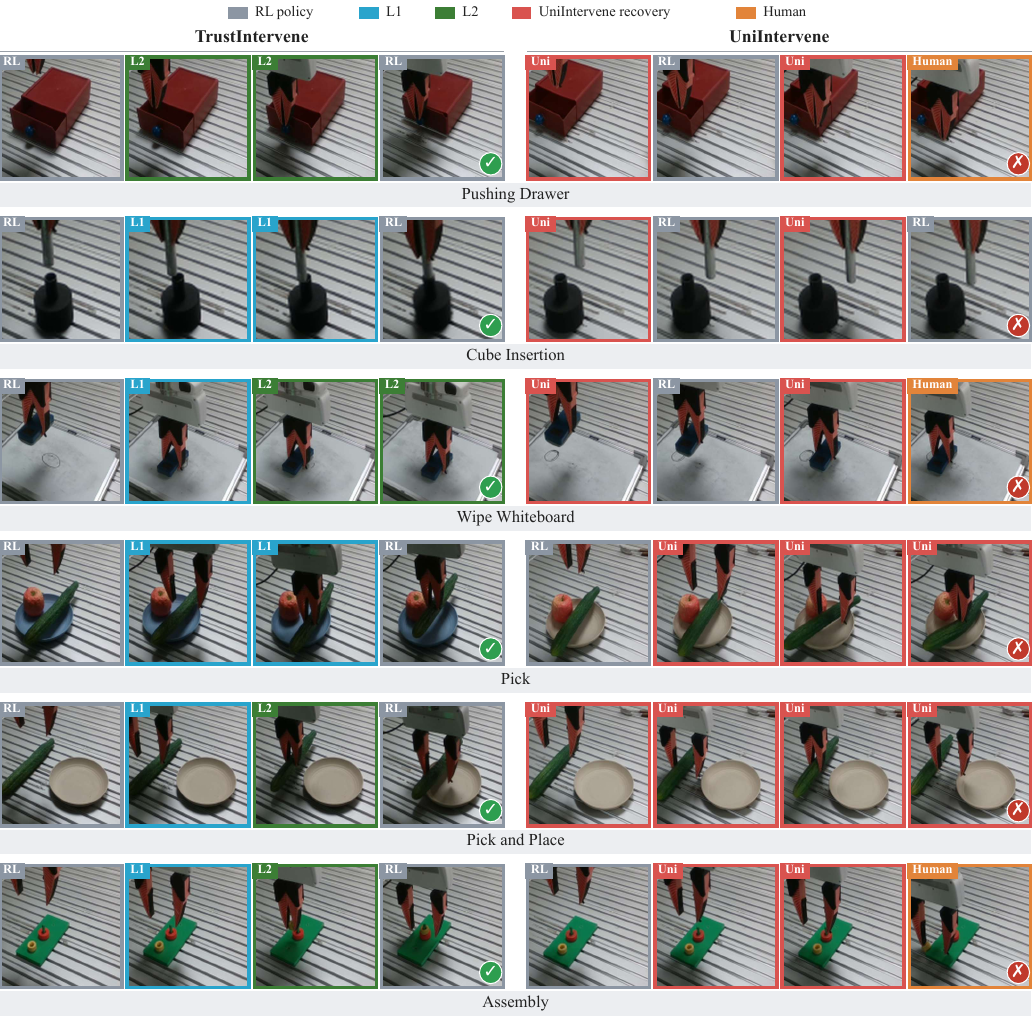}
    \caption{\textbf{Interventions across the six tasks.} Each side shows four fixed-camera frames from one training episode. Frame tags identify the controller. The final symbol gives the episode outcome. The Cube Insertion views are cropped around the socket.}
    \label{fig:supp:cases}
\end{figure*}

\paragraph{Architecture.}
In Cosmos-Predict2.5-2B~\cite{ali2025world}, the Wan VAE encodes the current frame as one latent and the next four frames as a second latent predicted by the DiT. Four actions span one second at 4\,Hz. An MLP embeds the flattened actions and adds its output to the diffusion-timestep embedding of each DiT block. The text input is empty. After decoding, we recover each role mask, invert the camera-specific scaling, and set depth outside the mask to zero before the metric readout in Eq.~\ref{eq:imagine}.

The progress head in Eq.~\ref{eq:head} compresses tokens from frozen DiT blocks 6, 13, and 20 for each frame and view. A learned query pools the concatenated outputs of the two views before the final MLP.

\subsection{Intervention Agent}
\label{sec:supp:impl:agent}

\paragraph{Trigger.}
The trigger in Eq.~\ref{eq:trigger} uses $m=4$, $m'=2$, and $\tau_v=0.01$. Its history contains only policy steps and resets whenever control returns to $\pi_\theta$.

\paragraph{Memory bank.}
We build $\mathcal{R}$ offline using the online perception pipeline. Each task's demonstrations supply the goal relations $\bar d$, displacement bound $\rho$, and map $J$ for each moving role. All six tasks share the trigger and relation thresholds.

\paragraph{\Lone{} skills.}
The relation tolerance in Sec.~\ref{sec:hierarchy} is $\tau_{\text{rel}}=15$\,mm. For tasks with learned gripper control, either camera can confirm that the object remains still relative to the moving gripper. Before an approach, \Lone{} reopens a prematurely closed gripper. Each gripper command waits for confirmation from the measured opening.

In Cube Insertion and Wipe Whiteboard, the gripper holds the insert or eraser throughout, so the stage remains carry. For fixed-gripper tasks, we select the three demonstrations whose image-plane target positions are closest to the current target position. Their mean terminal relation gives $\bar d$ in the fixed-camera frame. The map $J$ relates robot-frame translation commands to motion in that camera frame.

\paragraph{\Ltwo{} safe fallback.}
\Ltwo{} keeps the retrieved demonstration fixed and uses bounded steps to reach its path before tracking the remaining waypoints.

\subsection{Online Certification}
\label{sec:supp:impl:loop}

Before executing an \Lone{} correction, RoleWorld uses 10 denoising steps to predict four frames from each camera. The progress head uses the last predicted frame from both views and their respective initial observations. The 3D relation in Eq.~\ref{eq:cert} comes from the last predicted fixed-camera frame. We set the \Lone{} budget to $N_1=30$ action steps. A rejected proposal or exhaustion of this budget passes control to \Ltwo{}, as described in Sec.~\ref{sec:loop}.

\section{Supplementary Experiments}
\label{sec:supp:experiments}
\subsection{Human Effort and Agent Intervention Share}
\label{sec:supp:humansteps}
TrustIntervene uses fewer operator steps per training episode than HIL-SERL on all six tasks and fewer than UniIntervene on five (Table~\ref{tab:supp:steps}). On Wipe Whiteboard, TrustIntervene averages 10.68 operator steps per episode versus 8.71 for UniIntervene. HIR in Table~\ref{tab:main} measures operator steps as a fraction of all training steps.

For each task, the agent's share of intervention steps in Fig.~\ref{fig:supp:agentsteps} is
\begin{equation}
\eta=\frac{N_{\mathrm{agent}}}{N_{\mathrm{agent}}+N_{\mathrm{human}}}
    =\frac{\text{Agent IR}}{\text{Agent IR}+\text{HIR}} .
\label{eq:supp:offload}
\end{equation}

For TrustIntervene, $N_{\mathrm{agent}}$ includes both \Lone{} and \Ltwo{}. On Pick, the agent executes 62.0\% of intervention steps for TrustIntervene and 57.3\% for UniIntervene, corresponding to 21.4\% and 31.5\% of all training steps, respectively.

\subsection{Effectiveness of Time Reversal in RoleWorld}
\label{sec:supp:roleworld}
\label{sec:supp:reversal}
Table~\ref{tab:wm_ablation} evaluates forward prediction. Table~\ref{tab:supp:reversal} tests whether time-reversal augmentation improves backward prediction under the same LIBERO initialization, forward demonstrations, seed, and optimization settings. One model also trains on 3,018 reversed demonstration windows. On 394 windows from 50 online trajectories, each model predicts the preceding four frames from the final observation and inverse commands. We average PSNR and LPIPS across both views and all four frames. At step four, we measure mask IoU in both views and median pixel error for gripper and object centroids localized by all models in the fixed view. For roles moving at least 2\,cm, we average the cosine similarity between predicted and recorded displacements in the fixed view.

\begin{table}[!htb]
    \centering
    \captionsetup{skip=3pt}
    \caption{\textbf{Time reversal during RoleWorld training.} The first five metrics compare predictions with reversed recordings. Retreat is the predicted retreat rate under reversed translation commands.}
    \label{tab:supp:reversal}
    \footnotesize
    \setlength{\tabcolsep}{2pt}
    \begin{tabular*}{\linewidth}{@{}l@{\extracolsep{\fill}}cccccc@{}}
        \toprule
        & \multicolumn{5}{c}{Reversed clips} & Opposite command \\
        \cmidrule(lr){2-6}\cmidrule(l){7-7}
        Training clips & PSNR$\uparrow$ & LPIPS$\downarrow$ & Pos.$\downarrow$ & IoU$\uparrow$ & Dir.$\uparrow$ & Retreat$\uparrow$ \\
        & dB & & px & \% & & \% \\
        \midrule
        Forward only    & 25.57 & 0.075 & 4.40 & 69.1 & 0.63 & 68.2 \\
        + Time reversal & \textbf{26.31} & \textbf{0.060} & \textbf{3.74} & \textbf{73.1} & \textbf{0.79} & \textbf{83.1} \\
        \bottomrule
    \end{tabular*}
\end{table}

The last column uses 154 windows in which the gripper approaches the object by at least 1\,cm. From the original first frame, we reverse only the translation commands. The predicted final gripper--object distance exceeds its initial value in 68.2\% of windows with forward-only training and 83.1\% with time-reversal augmentation.

\subsection{Recovery Trajectories and Predicted Progress}
\label{sec:supp:trajectoryprogress}

To visualize how TrustIntervene intervenes during online RL, we plot 3D end-effector trajectories from representative rollouts of Pick, Pick and Place, and Assembly in Fig.~\ref{fig:supp:interventionpaths}. We use different colors for \Lone{} and \Ltwo{} interventions. In these rollouts, \Lone{} restored spatial relations between task roles. In difficult states where \Lone{} proposed an unreliable correction, \Ltwo{} took over and helped complete the task.

Fig.~\ref{fig:supp:progressprofiles} plot the predicted progress of successful and failed episodes from four tasks over normalized episode time. Across all analyzed episodes, mean final progress was 0.831 for successes and 0.455 for failures. These results confirm the plausibility of the predicted trends and the effectiveness of the progress prediction model.


\subsection{Intervention Cases}
\label{sec:supp:cases}

To visualize how recovery unfolds after a policy error, we compare TrustIntervene and UniIntervene across all six tasks in Fig.~\ref{fig:supp:cases}.
Each row pairs a successful TrustIntervene episode without human input with a failed UniIntervene episode. We show four keyframes per training episode, labeling the active controller in each frame and marking the final outcome.

In Cube Insertion, the tip remains beside the socket after UniIntervene returns control to the RL policy, whereas \Lone{} aligns the tip so the policy can complete the insertion. In Wipe Whiteboard, the operator takes over after UniIntervene's recovery attempts, while \Lone{} positions the eraser over the mark and \Ltwo{} completes the wipe.

These cases illustrate two distinct modes of successful recovery. An intervention can either restore a task configuration from which the RL policy subsequently completes the task or directly accomplish the remaining task objectives through demonstration-guided fallback.

\end{document}